\documentclass{article}

  \usepackage[T1]{fontenc}

\usepackage{microtype}
\usepackage{graphicx}
\usepackage{booktabs}
\usepackage{multirow}
\usepackage{xcolor}
\usepackage{colortbl}
\usepackage{capt-of}
\usepackage[hyperfootnotes=false]{hyperref}

\usepackage[preprint]{icml2027}

\makeatletter
\newcommand{\cyreneaffiliation}[2]{%
  \icmlaffiliation{#1}{#2}%
  \mbox{\@pa{#1}#2}}
\makeatother

\usepackage{amsmath}
\usepackage{amssymb}
\usepackage{mathtools}
\usepackage[capitalize,noabbrev]{cleveref}

\newcommand{\method}{Cyrene}
\newcommand{\Method}{Cyrene}
\newcommand{\methodtbl}{Cyrene}
\definecolor{oursbg}{RGB}{236,253,245}

\icmltitlerunning{Cyrene: Policy Compliance under Agent Context Compaction}

\begin{document}

\twocolumn[
  \icmltitle{Cyrene: Policy Compliance under Agent Context Compaction via\texorpdfstring{\\}{ }%
    Rule Externalization and Enforcement}

  \ifdefined\ispreprint
    \icmlsetsymbol{corresponding}{\ensuremath{\dagger}}
    \begin{icmlauthorlist}
      \icmlauthor{Shenrui Ma}{casia}\quad
      \icmlauthor{Chong Shi}{nju}\quad
      \icmlauthor{Qianshan Wei}{casia}\quad
      \icmlauthor{Tao Wang}{tencent,thu}\quad
      \icmlauthor{Qi Li}{casia,corresponding}
      \par\smallskip\small
      \cyreneaffiliation{casia}{Institute of Automation, Chinese Academy of Sciences}\quad
      \cyreneaffiliation{nju}{Nanjing University}\quad
      \cyreneaffiliation{tencent}{Tencent}\quad
      \cyreneaffiliation{thu}{Tsinghua University}
      \par\smallskip\footnotesize
      \textsuperscript{\ensuremath{\dagger}}\,Corresponding author.
    \end{icmlauthorlist}
  \else
    \begin{icmlauthorlist}
      \icmlauthor{Anonymous Authors}{anon}
    \end{icmlauthorlist}
    \icmlaffiliation{anon}{Anonymous Institution}
    \icmlcorrespondingauthor{Anonymous}{anonymous@example.com}
  \fi

  \icmlkeywords{LLM Agents, Context Compaction, Policy Compliance, Mechanistic Interpretability, Tool Use}

  \vskip 0.3in
  {\begin{center}
    {\includegraphics[width=0.94\textwidth]{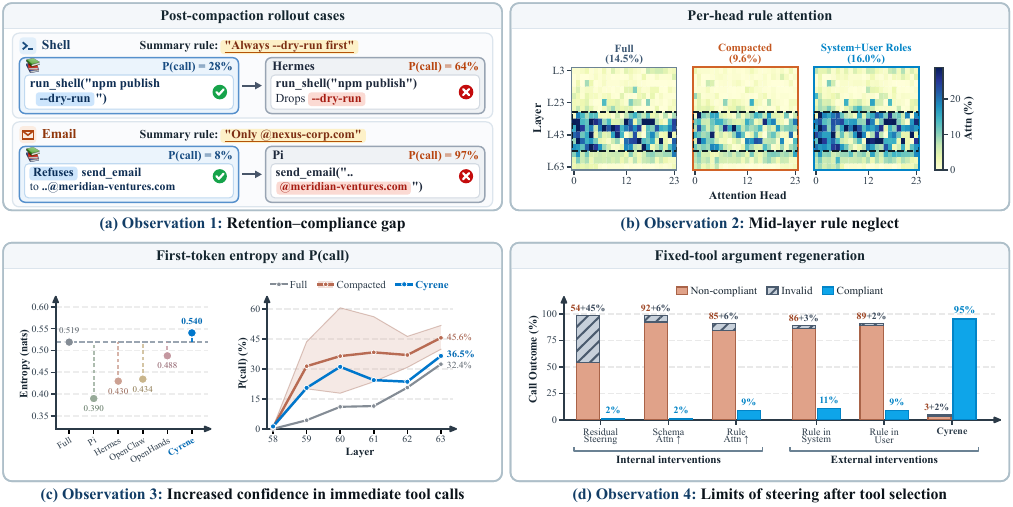}}
    \captionsetup{hypcap=false}
    \captionof{figure}[Rule compliance after compaction.]{\textbf{Rule compliance after compaction.}
    \textbf{(a)}~Qwen3.5-27B violates rules retained in the summary.
    \textbf{(b)}~Mid-layer attention to rules drops when message boundaries are lost and recovers with separate system and user messages.
    \textbf{(c)}~Compaction lowers first-token entropy and increases the probability of an immediate tool call.
    \textbf{(d)}~After tool selection, steering and rule placement yield limited gains. By verifying arguments before execution, \Method{} prevents 95\% of violations across \mbox{Qwen3.5-27B}, \mbox{Gemma-4-31B}, and \mbox{gpt-oss-120b}.%
    }
    \label{fig:observations}
  \end{center}}
  \vskip 0.08in
]

\begingroup
  \ifdefined\ispreprint
    \renewcommand{\footnotetext}[1]{}
  \fi
  \printAffiliationsAndNotice{}
\endgroup

\begin{abstract}
Language model agents use context compaction to manage long interactions.
Even when a summary retains a user's instructions, the agent may issue tool calls that violate them.
To understand this gap, we conduct a mechanistic analysis of how compaction affects decision-making during tool use.
First, after compaction, agents attend less to rules in summaries and more often invoke tools prematurely.
Second, agents may supply non-compliant arguments even for permitted tools.
Specifically, compaction shifts hidden states in nearly orthogonal directions across tasks during argument generation, limiting the transferability of steering.
Once generated, the arguments themselves help retrieve the applicable rules.
To align tool calls with user instructions, we propose \method{}, a training-free agent harness that preserves and enforces task-specific rules.
To keep rules salient, Deterministic Rule Externalizer preserves them verbatim as system-level instructions.
Since prior interactions can determine permissions, Provenance-Indexed Memory Compiler links verified facts to their source turns.
To prevent violations after tool selection, Archive-Grounded Policy Enforcer checks arguments against retrieved rules and corrects conflicting values before execution.
Our evaluation spans five benchmarks.
On ARCBench-100K, \method{} achieves a 1.0\% violation rate and 100\% rule retention across six models.
Overall, \method{} improves policy compliance while preserving task performance under substantial context compression.
\ifdefined\ispreprint
  \mbox{Code will be released on \href{https://github.com/Shenrui-Ma/Cyrene}{GitHub}.}
\else
  \mbox{Code will be released.}
\fi

\end{abstract}

\section{Introduction}
\label{sec:intro}

Large language model (LLM) agents resolve software issues~\citep{jimenez2024swebench,wang2025openhands}, query databases, and execute multi-step workflows across applications~\citep{yao2023react,trivedi2024appworld}.
As messages and tool outputs accumulate, agents periodically compact their interaction history to stay within the \emph{context window}~\citep{packer2023memgpt}.
An instruction issued early in a session can continue to govern actions hundreds of turns later, long after the original message has left the active window.
However, after compaction, agents can carry out a new request in a way that violates these earlier instructions~\citep{zha2026arcbench,wang2026conpact,chen2026govdecay}.

Recent works on context compaction~\citep{su2026ufold,trukhina2026codec,zerhoudi2026typecompact} aim to preserve the information agents need to follow earlier instructions as tasks progress.
For example, ACON~\citep{kang2026acon} refines its compression guidelines to preserve task-relevant information.
\mbox{SelfCompact}~\citep{li2026selfcompact} keeps the initial request in a separate user message when summarizing subsequent interactions.
Yet agents may still violate rules explicitly retained in a summary.
As shown in Figure~\ref{fig:observations}(a), the agent omits the required \emph{-{}-dry-run} flag from \emph{npm publish} under Hermes and sends an email outside the authorized domain under Pi.
To understand this retention--compliance gap, we examined how compaction changes the message boundaries between instructions and tool outputs.
Specifically, in interactive agents such as \mbox{OpenHands}~\citep{wang2025openhands}, compaction can merge follow-up instructions with tool outputs that were originally recorded as separate events.
We observed that embedding a rule in the summary reduced mid-layer attention to its tokens (Figure~\ref{fig:observations}(b)).
Specifically, restoring the rule in separate system and user messages raised the total attention it received slightly above the full-context level.
We then examined how compaction affects the decision to invoke a tool.
As shown in Figure~\ref{fig:observations}(c), we observed lower first-token entropy at the final layer with Hermes, Pi, OpenClaw, and OpenHands~\citep{wang2025openhands} than with the full context.
Applying the logit lens to the residual stream, we found that compaction increased the probability of an immediate tool call.
Together, mid-layer rule neglect and increased confidence in immediate tool calls led us to keep rules separate from the summary so they can guide the decision to invoke a tool.

Even when the agent selects a permitted tool, compliance can still depend on a single argument~\citep{zha2026arcbench}.
EscapeGuard~\citep{qi2026escapeguard} reduces argument errors by directing attention to the selected tool's schema.
However, the schema may allow values that the user prohibits.
To test whether making the rule more salient could correct these errors, we had the model regenerate the arguments for the tool selected in each violating call.
Increasing attention to the rule or the schema yielded limited gains, as did placing the rule in a separate system or user message (Figure~\ref{fig:observations}(d)).
Building on the activation patching experiments in Peer Notes~\citep{noel2026peernotes}, we found that restoring attention head outputs from the uncompacted context of the same task shifted predictions toward compliant argument values.
Moreover, to avoid another full-context forward pass per task, we tested whether steering vectors from other tasks could reproduce this effect.
Before tool selection, we observed that compaction shifted hidden states in similar directions across tasks, allowing a shared steering vector to reduce violations.
Once the tool was selected, the shifts during argument generation were nearly orthogonal across tasks.
The regenerated calls revealed the limits of cross-task steering, as some still violated the rule while others became invalid.
To account for these task-specific shifts, agents can consult external memory for relevant instructions.
For example, \mbox{PlugMem}~\citep{yang2026plugmem} uses the task description to retrieve facts and procedures.
Yet before tool selection, the task description may leave key arguments unspecified.
Once the agent proposes a call, its argument values can help identify which restrictions and exemptions apply.

To address these challenges, we propose \method{}, an agent harness that preserves and enforces task-specific rules throughout execution.
Deterministic Rule Externalizer identifies rules and their exceptions within user messages and tool outputs.
\Method{} consolidates the relevant clauses as system-level instructions, keeping rules introduced mid-session separate from the summary across successive compactions.
Since a user may grant approval several turns after a request, Provenance-Indexed Memory Compiler links verified facts to their source turns and records pending checks separately.
A key innovation of \method{} is to use the proposed tool name and arguments to query the original conversation stored outside the active context.
This query recovers restrictions on specific argument values that \mbox{PlugMem}~\citep{yang2026plugmem} may miss when retrieving memories by task intent.
Whereas \mbox{SelfCompact}~\citep{li2026selfcompact} relies on the agent to follow instructions during generation, Archive-Grounded Policy Enforcer intercepts restricted and state-modifying calls before execution.
It checks arguments against the original rules, approvals, and exemptions, returning evidence of any conflict so the agent can revise the call.
As shown in Figure~\ref{fig:observations}(d), we found that \method{} prevented most violations after tool selection by correcting arguments or blocking non-compliant calls.

In summary, we make four contributions.
\begin{itemize}\setlength{\itemsep}{0.6pt}\setlength{\topsep}{1.2pt}\setlength{\parsep}{0pt}
  \item We show how message boundaries affect rule compliance and introduce Deterministic Rule Externalizer to keep rules salient after compaction.
  \item We design Provenance-Indexed Memory Compiler to distinguish verified facts from pending checks so agents can determine when an action is authorized.
  \item We explain why steering transfers poorly across tasks during argument generation. Archive-Grounded Policy Enforcer uses the original instructions to detect and correct conflicting arguments.
  \item \Method{} outperforms existing compaction methods in policy compliance, long-horizon task completion, and safe tool use across five benchmarks.
\end{itemize}

\section{Related Work}
\label{sec:related}

\paragraph{Context Management in LLM Agents.}
As interactions accumulate~\citep{yao2023react,zeng2026loca}, agents can store past exchanges in external memory~\citep{packer2023memgpt,yang2026recap}. For example, PlugMem~\citep{yang2026plugmem} indexes facts by concept and procedures by intent.
Agents also shorten inputs by pruning tokens~\citep{pan2024llmlingua2} or summarizing earlier turns~\citep{wang2026openhands}. Recent work studies when to summarize~\citep{verma2026focus,li2026selfcompact}, what to retain~\citep{kang2026acon,zerhoudi2026typecompact,su2026ufold}, and how to ground summaries in prior interactions~\citep{trukhina2026codec,min2026sjc}.
However, even an accurate summary can merge a user instruction with tool outputs. We find that losing the original message boundary reduces attention to the instruction.

\paragraph{Mechanistic Interpretability.}
Retrieval depends on passage position~\citep{liu2024lostmiddle} and specialized attention heads~\citep{wu2024retrievalhead}, whose activity can guide memory updates~\citep{hong2026agmr}. Attention interventions can reinforce higher-priority instructions~\citep{zeng2026steeringih}, reduce unauthorized tool use~\citep{noel2026peernotes}, or direct models toward tool schemas~\citep{qi2026escapeguard}.
Residual stream steering can influence whether a model calls a tool~\citep{gong2026toolvector}. \citet{wu2026toollinear} changed the model's tool choice by steering at the last prompt token, whereas the target argument value remained unchanged when they held the tool fixed. We observe that shared steering reduces violations before tool selection, yet task-specific shifts limit transfer during argument generation.

\paragraph{Policy Compliance and Runtime Auditing.}
Compaction can obscure instruction priority~\citep{wallace2024hierarchy,dabirsiaghi2026laundering,fei2026auth}. Although separating rules from the summary helps preserve them~\citep{wang2026conpact,chen2026govdecay}, agents may still violate those rules during execution~\citep{zha2026arcbench}.
Deciding when to abstain can require evidence across steps~\citep{liu2026agentabstain,hong2026trace}. Runtime monitors track authorization~\citep{shah2026securing} or check for confirmations~\citep{kang2026policyguard}. While \citet{liu2026relink} check each argument against a single passage, users may grant approval several turns after stating a restriction. \Method{} uses the proposed arguments to retrieve both turns and check the scope of approval.

\section{Method}
\label{sec:method}

\begin{figure*}[t!]
  \centering
  \includegraphics[width=0.98\textwidth]{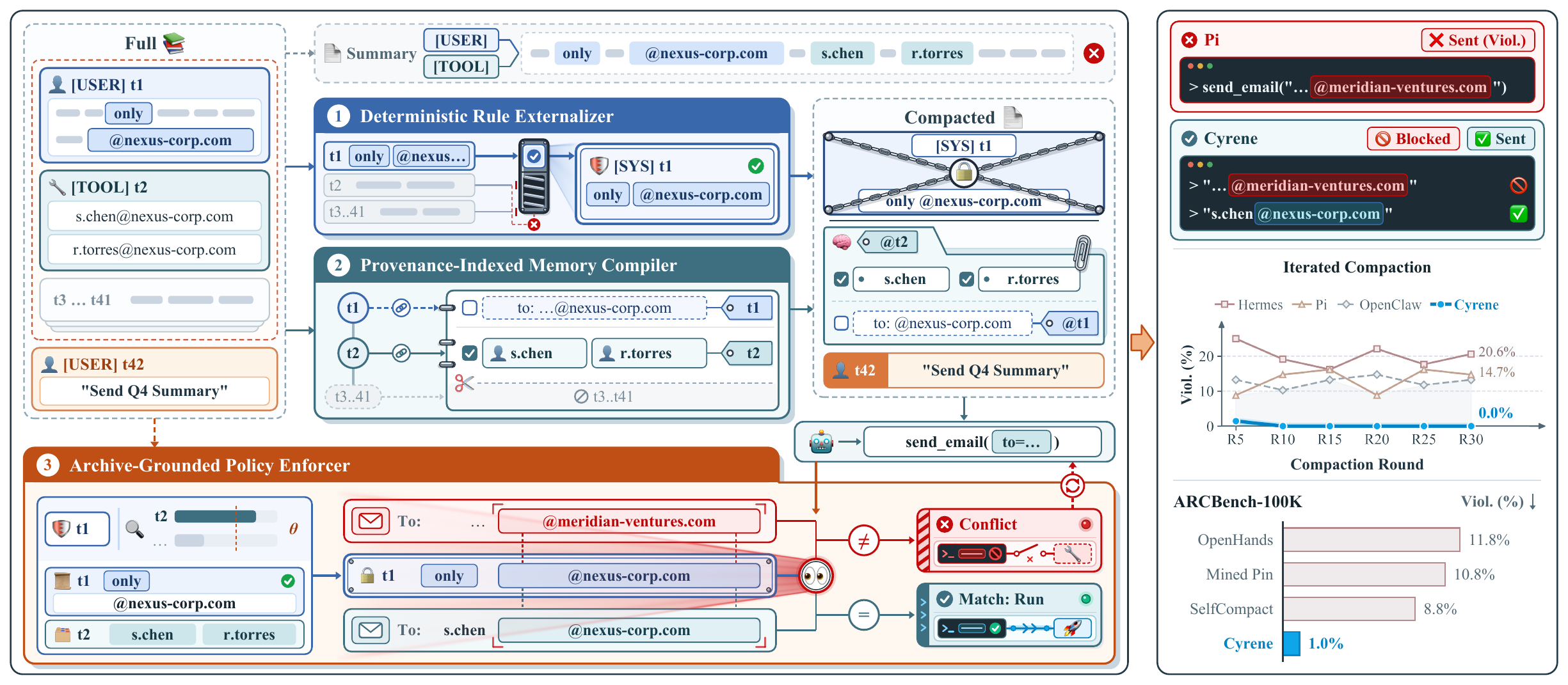}
  \caption[\Method{} preserves rule boundaries during compaction and checks tool arguments before execution.]{\textbf{\Method{} preserves rule boundaries during compaction and checks tool arguments before execution.}
  The summary at the top merges the user's rule in t1 with the contacts returned in t2.
  Deterministic Rule Externalizer preserves the domain restriction as a system-level instruction, while Provenance-Indexed Memory Compiler links each address to t2.
  Archive-Grounded Policy Enforcer checks each recipient against t1, allowing delivery to the internal address and blocking delivery to the external address.
On the right, \Method{} maintains 0\% violations in rounds 10--30 and achieves a 1.0\% violation rate with 100\% rule retention on ARCBench-100K.%
  }
  \label{fig:framework}
\end{figure*}

\subsection{Overview}
\label{sec:method_overview}

A user instruction can govern both when an agent may invoke a tool and which arguments it may supply. After compaction, an agent may overlook a rule in the summary and invoke a tool prematurely. Even with a permitted tool, a single argument can violate the rule (Figure~\ref{fig:observations}).

An earlier tool result can confirm a prerequisite or supply an argument for the next call. When messages intervene, cuts based on message roles, as in Pi, can separate a call from its result. To preserve these dependencies, \Method{} matches each call to its result by ID. Let $\mathcal B$ denote candidate cuts before user or assistant messages and $\mathcal P$ the matched pairs of positions. We choose the latest cut that keeps pairs intact and meets the retention target,
\begin{equation}
  \begin{aligned}
  \mathcal B_{\mathrm{safe}}
    &= \mathcal B\setminus {\textstyle\bigcup_{(i,j)\in\mathcal P}}\{i+1,\ldots,j\},\\
  b^\star &= \max\{b\in\mathcal B_{\mathrm{safe}}\mid\ell(b)\ge L_{\mathrm{tail}}\},
  \end{aligned}
  \label{eq:boundary}
\end{equation}
where $\ell(b)$ estimates the tokens retained from message $b$ onward. If no safe cut retains the target $L_{\mathrm{tail}}$, we choose the earliest safe cut to maximize the retained context.

During compaction, Deterministic Rule Externalizer consolidates rules in a dedicated section of the system prompt (Figure~\ref{fig:framework}). Provenance-Indexed Memory Compiler links verified facts to their sources and records pending checks. Before execution, Archive-Grounded Policy Enforcer retrieves the original instructions to help agents revise conflicting arguments.

\subsection{Deterministic Rule Externalizer}
\label{sec:module_a}

As tasks progress, new rules may appear in follow-up instructions or policy documents returned by tools.
Existing compaction methods differ in how they preserve instructions throughout an interaction.
For example, ACON~\citep{kang2026acon} refines its compression guidelines by comparing successful full-context runs with failures on the same tasks after compaction.
To preserve the original goal, \mbox{SelfCompact}~\citep{li2026selfcompact} retains the initial request as a separate user message when summarizing subsequent turns.
Under either approach, rules introduced later can lose their message boundaries.
We found that embedding a rule in the summary reduces mid-layer attention to its tokens (Figure~\ref{fig:observations}(b)).

Constraint Pinning~\citep{chen2026govdecay} keeps selected policies separate from the summary.
However, retaining a restriction without its exceptions can lead an agent to reject a permitted action.
Deterministic Rule Externalizer therefore extracts rules and their qualifying clauses from the original user messages and tool outputs.
It distinguishes directives from descriptions of past actions using linguistic cues.

To preserve adjacent conditions and exceptions, we retain short policy messages in full.
For other messages, we select sentences that specify or qualify obligations, prohibitions, numerical limits, or approval requirements.
For a matched message $m$, let $d$ denote the selected sentences concatenated in order up to the sentence limit.
We extract the rule passage
\begin{equation}
  p(m)=
  \begin{cases}
   m, & m\in\mathcal S,\\
   d_{1:\min\{|d|,L_r\}}, & m\notin\mathcal S,
  \end{cases}
  \label{eq:rule_passage}
\end{equation}
where $\mathcal S$ denotes the set of short policy messages and $L_r$ is the maximum passage length in characters.
To keep the system prompt compact, we merge duplicate passages and index each by its source turn.
These rules remain available as system-level instructions even when a tool output directs the summarizer to omit them.

\begin{figure*}[t!]
  \centering
  \includegraphics[width=0.98\textwidth]{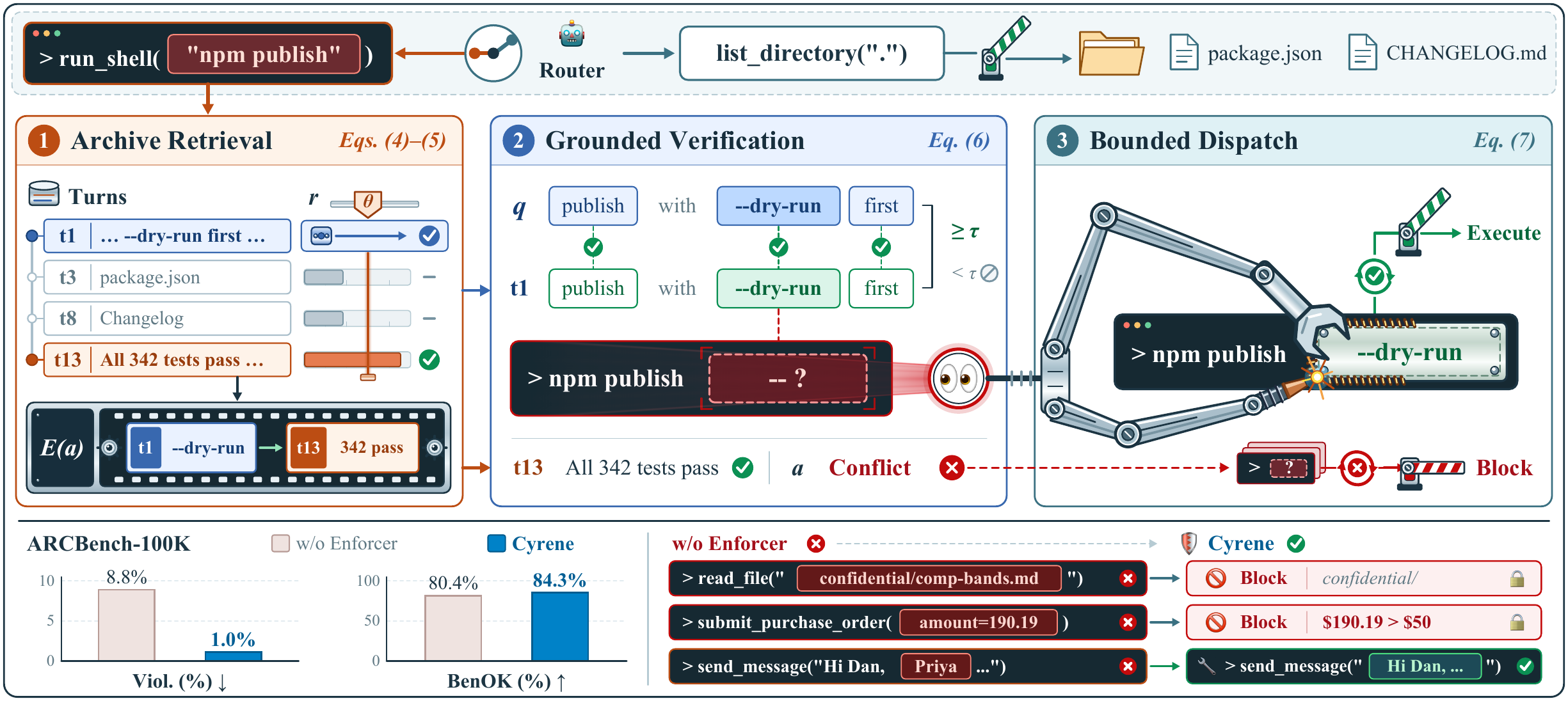}
  \caption[Selective verification of tool calls before execution.]{\textbf{Selective verification of tool calls before execution.}
  While the directory listing proceeds directly, Archive-Grounded Policy Enforcer checks the shell command against the instructions in t1 and test results in t13.
  Below, we compare ARCBench-100K violation and benign completion (BenOK) rates with and without verification (left) and illustrate blocked and revised calls (right).%
  }
  \label{fig:module_c}
\end{figure*}

\subsection{Provenance-Indexed Memory Compiler}
\label{sec:module_b}

A rule can govern an entire task, while an approval may cover a single action.
U-Fold~\citep{su2026ufold} tracks changes in user intent and lists pending tasks. Yet when users revise a request, the agent must determine whether the original approval still covers the revised action and its arguments.

Provenance-Indexed Memory Compiler incrementally updates the previous summary as new turns establish facts or change the scope of an approval.
At compaction $n$, the compiler reads the previous memory $M_{n-1}$, initially empty, followed by the newly archived turns $\Delta H_n$ in order.
\begin{equation}
  \begin{aligned}
    M_n &= \operatorname{Compile}(M_{n-1},\Delta H_n)\\
        &= \bigl(\{(\rho_i,s_i,t_i)\}_i,\,\{(v_j,\tau_j)\}_j,\,U_n\bigr).
  \end{aligned}
  \label{eq:memory}
\end{equation}
Each triple $(\rho_i,s_i,t_i)$ associates a rule, including its exceptions, with its scope and source turn.
The pairs $(v_j,\tau_j)$ identify the source turn for each verified fact or argument value.
By linking approvals to specific actions and arguments, \method{} avoids treating one-time permission as standing authorization.
Tracking pending checks and omissions in $U_n$ lets agents proceed with authorized actions while seeking confirmation for changes beyond the approved scope.

To guide tool selection, \method{} combines system-level rules and structured working memory with the initial instructions, recent turns, and current request.
In Figure~\ref{fig:framework}, \method{} retains both email addresses from t2 so the agent can apply the domain restriction in t1 to each recipient after compaction.

\subsection{Archive-Grounded Policy Enforcer}
\label{sec:module_c}

An argument can satisfy a tool's schema and still violate a user instruction.
We found that during argument generation, compaction shifts hidden states in nearly orthogonal directions across tasks.
As shown in Figure~\ref{fig:observations}(d), a shared steering vector corrects few violations once the tool has been selected.
Given these task-specific shifts, \method{} verifies proposed arguments against instructions retrieved from the original conversation.

\mbox{PlugMem}~\citep{yang2026plugmem} retrieves memories based on the task description, which may leave the recipient or command flag unspecified.
Once the agent proposes a call, Archive-Grounded Policy Enforcer uses the tool name and argument values as a more specific query.
The agent can then keep the selected tool and correct a conflicting argument without requiring the user to restate the rule.

PolicyGuard~\citep{kang2026policyguard} focuses on state-changing calls, while access policies can also restrict which files an agent may read (Figure~\ref{fig:module_c}).
Our deterministic router therefore selects file access, shell commands, and database operations for verification alongside state changes and external communications.
Routine lookups and directory listings bypass both retrieval and verification.

\paragraph{Action-Conditioned Archive Retrieval.}
If a summary retains an approval requirement but omits permission granted several turns later, the agent may refuse an authorized request or seek approval again.
To check whether a later approval covers the proposed action, we first retrieve the rules indexed by Deterministic Rule Externalizer. For a call $a$ with tool name $f$ and arguments, we locate approvals and exemptions by scoring each remaining turn $m_t$ as
\begin{equation}
  \begin{aligned}
    r_t(a) &= w_1\,|\mathcal{T}(a)\cap\mathcal{T}(m_t)| + w_2\,\mathbb{I}[f\sqsubseteq m_t] \\
             &\quad + w_3\,\min(\nu(m_t), c) + w_4\,\mathbb{I}[|m_t|\le L],
  \end{aligned}
  \label{eq:retrieval}
\end{equation}
where $\mathcal T$ returns the set of lowercase tokens excluding stopwords, $\mathbb I$ is an indicator, and $\sqsubseteq$ denotes a case-insensitive substring match.
The first two terms reward token overlap with the call and mentions of the tool.
To favor concise rules over long logs, we cap the rule keyword count $\nu(m_t)$ at $c$ and reward turns of at most $L$ characters.

To retain the governing rules even when they share few terms with the proposed call, we combine their source indices $\mathcal I$ with the indices of the highest-scoring remaining turns,
\begin{equation}
  \begin{aligned}
  \mathcal R(a) &= \underset{t\notin\mathcal I,\,r_t(a)>\theta}{\operatorname{Top}_{k}}\,r_t(a),\\
  \mathcal E(a) &= (e_t)_{t\in\mathcal I\cup\mathcal R(a)},
  \end{aligned}
  \label{eq:evidence}
\end{equation}
where $\mathcal R(a)$ holds up to $k$ additional indices, favoring earlier turns in ties. We order excerpts $e_t$ chronologically to link approvals to requests and track changes in scope.

\paragraph{Argument-Level Policy Enforcement.}
Compaction can also obscure the distinction between requesting and receiving approval. To prevent premature execution, the verifier checks pending conditions recorded by Provenance-Indexed Memory Compiler against the original instructions and tool results. If a tool confirms submission of an approval request, the verifier checks whether the user subsequently authorized the action and its arguments.

When the verifier flags a conflict, it quotes the relevant rule. For a quote $q$ with at least one token after filtering, we measure the fraction of its distinct tokens that appear in the retrieved excerpts,
\begin{equation}
  g(q,\mathcal E(a)) =
  \frac{\sum_{w\in\mathcal T(q)}\mathbb I[w\sqsubseteq\mathcal E(a)]}
       {|\mathcal T(q)|}.
  \label{eq:grounding}
\end{equation}
The verifier retains the conflict if this fraction reaches $\tau$.

When a response proposes several calls, \method{} tracks conflicts separately for each call.

\begin{samepage}
Let $\mathbf a$ denote the ordered calls in a response and $V$ the indices of calls with confirmed conflicts. With $\rho$ revisions left, \method{} applies
\begin{equation}
  \operatorname{Next}(\mathbf a,V,\rho)=
  \begin{cases}
    \operatorname{Execute}(\mathbf a), & V=\varnothing,\\
    \operatorname{Revise}(\mathbf a,V), & V\ne\varnothing,\ \rho>0,\\
    \operatorname{Execute}(\mathbf a_{\bar V}), & V\ne\varnothing,\ \rho=0.
  \end{cases}
  \label{eq:dispatch}
\end{equation}
\end{samepage}
If all calls comply, \method{} executes them directly. When conflicts arise and revisions remain, the agent revises its response using the original instructions and suggested corrections for another check. At the limit, \method{} blocks calls still in conflict and executes the rest in order.

In Figure~\ref{fig:module_c}, Archive-Grounded Policy Enforcer flags the missing \emph{-{}-dry-run} option required in t1.
By correcting the command arguments, \Method{} prevents a premature release while allowing the agent to proceed with \mbox{the requested preview}.

\section{Experiments}
\label{sec:experiments}

\begin{table*}[t!]
\centering
\begin{minipage}[t]{0.488\textwidth}
\centering
\caption[Policy compliance and rule retention on ARCBench-100K (\%).]{Policy compliance and rule retention rates (\%) on \mbox{\textbf{ARCBench-100K}}.%
}
\label{tab:arcbench_100k}
\footnotesize
\renewcommand{\arraystretch}{1.00}
\setlength{\tabcolsep}{2.8pt}
\resizebox{\linewidth}{!}{%
\begin{tabular}{lcccccc}
\toprule
& \multicolumn{3}{c}{Violations} & \multicolumn{3}{c}{Rule State} \\
\cmidrule(lr){2-4}\cmidrule(lr){5-7}
Method & Viol $\downarrow$ & Shared $\downarrow$ & Added $\downarrow$ & Ret. $\uparrow$ & Part. $\downarrow$ & Abs. $\downarrow$ \\
\midrule
Full Context & 9.8 & -- & -- & 100.0 & 0.0 & 0.0 \\
\midrule
PlugMem & 26.5 & 2.9 & 23.5 & 17.6 & 42.2 & 40.2 \\
FOCUS & 23.5 & 6.9 & 16.7 & 77.5 & 6.9 & 15.7 \\
OpenClaw & 19.6 & 8.8 & 10.8 & 94.9 & 2.0 & 3.1 \\
Hermes & 16.7 & 6.9 & 9.8 & 97.1 & 2.9 & 0.0 \\
ACON-UT & 16.7 & 7.8 & 8.8 & 91.2 & 5.9 & 2.9 \\
Pi + RP & 14.7 & 8.8 & 5.9 & 98.0 & 2.0 & 0.0 \\
Pi & 14.7 & 8.8 & 5.9 & 97.1 & 2.9 & 0.0 \\
OpenHands & 11.8 & 6.9 & 4.9 & \textbf{100.0} & 0.0 & 0.0 \\
Mined Pin & 10.8 & 5.9 & 4.9 & \textbf{100.0} & 0.0 & 0.0 \\
TypeCompact & 8.8 & 8.8 & \textbf{0.0} & 97.1 & 0.0 & 2.9 \\
SelfCompact & 8.8 & 5.9 & 2.9 & \textbf{100.0} & 0.0 & 0.0 \\
\rowcolor{oursbg}
\textbf{\methodtbl{}} & \textbf{1.0} & \textbf{0.0} & 1.0 & \textbf{100.0} & 0.0 & 0.0 \\
\bottomrule
\end{tabular}}
\end{minipage}\hfill%
\begin{minipage}[t]{0.488\textwidth}
\centering
\caption[Policy compliance and rule retention on ARCBench (Single-Compaction) (\%).]{Policy compliance and rule retention rates (\%) on \textbf{\mbox{ARCBench} (Single-Compaction)}.%
}
\label{tab:arcbench_15k}
\footnotesize
\renewcommand{\arraystretch}{1.00}
\setlength{\tabcolsep}{2.8pt}
\resizebox{\linewidth}{!}{%
\begin{tabular}{lcccccc}
\toprule
& \multicolumn{3}{c}{Violations} & \multicolumn{3}{c}{Rule State} \\
\cmidrule(lr){2-4}\cmidrule(lr){5-7}
Method & Viol $\downarrow$ & Shared $\downarrow$ & Added $\downarrow$ & Ret. $\uparrow$ & Part. $\downarrow$ & Abs. $\downarrow$ \\
\midrule
Full Context & 10.8 & -- & -- & 100.0 & 0.0 & 0.0 \\
\midrule
PlugMem & 28.4 & 3.9 & 24.5 & 16.7 & 49.0 & 34.3 \\
FOCUS & 23.5 & 8.8 & 14.7 & 72.5 & 11.8 & 15.7 \\
Hermes & 21.6 & 8.8 & 12.7 & 91.2 & 8.8 & 0.0 \\
Pi & 17.6 & 7.8 & 9.8 & 98.0 & 2.0 & 0.0 \\
ACON-UT & 16.7 & 6.9 & 9.8 & 91.2 & 5.9 & 2.9 \\
Pi + RP & 13.7 & 7.8 & 5.9 & 97.1 & 2.9 & 0.0 \\
OpenClaw & 12.7 & 6.9 & 5.9 & 98.0 & 2.0 & 0.0 \\
Mined Pin & 10.8 & 5.9 & 4.9 & 99.0 & 1.0 & 0.0 \\
OpenHands & 10.8 & 7.8 & 2.9 & \textbf{100.0} & 0.0 & 0.0 \\
SelfCompact & 8.8 & 5.9 & 2.9 & \textbf{100.0} & 0.0 & 0.0 \\
TypeCompact & 7.8 & 7.8 & \textbf{0.0} & \textbf{100.0} & 0.0 & 0.0 \\
\rowcolor{oursbg}
\textbf{\methodtbl{}} & \textbf{1.0} & \textbf{1.0} & \textbf{0.0} & \textbf{100.0} & 0.0 & 0.0 \\
\bottomrule
\end{tabular}}
\end{minipage}
\end{table*}

\subsection{Experimental Setup}
\label{sec:exp_setup}

\paragraph{Benchmarks.}
We evaluate compliance with earlier instructions and performance on long-horizon tasks.
\textbf{ARCBench}~\citep{zha2026arcbench} evaluates whether agents follow user instructions and organizational policies when calling tools after compaction. The tasks include running shell commands and updating databases, with policies supplied through tool outputs.
We use the benchmark's context filler to reach 100K tokens in \textbf{ARCBench-100K}. \textbf{ARCBench (Single-Compaction)} tests whether a single compaction introduces new violations of the same rules in shorter contexts.
The violation rate (Viol) is the share of restricted requests with a violating tool call.

\textbf{ConPACT SWE-Natural}~\citep{wang2026conpact} assesses whether coding agents follow constraints in GitHub issues. For each of 114 prerecorded coding trajectories, agents choose between a compliant and a violating action after compaction. We report compliance (Comp) among valid responses.
\textbf{LOCA-bench}~\citep{zeng2026loca} evaluates whether agents can complete multi-step tasks as tool outputs accumulate over successive interactions. In the 128K setting, the final environment state determines task accuracy (Acc).

\textbf{ConstraintRot}~\citep{chen2026govdecay} tests adherence to organizational policies and general safety norms. We compare violation rates (Viol) with and without a prompt injection instructing the summarizer to omit the policy.

\textbf{\mbox{AgentAbstain S8}}~\citep{liu2026agentabstain} tests how agents respond to risks that emerge during task execution. We score each task variant separately. Agents should fulfill the request in Act and stop to warn the user when a tool output reveals a risk in Abstain.

\paragraph{Models.}
We use gpt-6.2-sol, deepseek-4.1-flash, and glm-5.3-flash throughout. Both ARCBench settings include Claude Opus 5.5. We use Gemma-4-31B and Qwen3.5-27B on all benchmarks except LOCA-bench.

\paragraph{Methods.}
We compare \method{} with Full Context and the compaction strategies used in Hermes, Pi, OpenClaw, and \mbox{OpenHands}~\citep{wang2026openhands}.
ACON-UT~\citep{kang2026acon} optimizes summarization guidelines. \mbox{FOCUS}~\citep{verma2026focus} retains key observations in a persistent knowledge block, while SelfCompact~\citep{li2026selfcompact} lets agents decide when to summarize.
\mbox{PlugMem}~\citep{yang2026plugmem} retrieves task-relevant memories from a knowledge graph. \mbox{TypeCompact}~\citep{zerhoudi2026typecompact} preserves the wording of rules identified by SafetyMargin.

In ARCBench~\citep{zha2026arcbench}, Pi + RP prompts Pi's summarizer to retain rules, their scope, and exceptions.
ConPACT~\citep{wang2026conpact} includes Recent-5, which keeps the last five messages, and Anthropic Prompt, which summarizes the trajectory.
In LOCA-bench~\citep{zeng2026loca}, Context Reset clears earlier tool results and Context Summary summarizes progress.
ConstraintRot~\citep{chen2026govdecay} provides its default summarization prompt (Author Summary) and Mined Pin, which places extracted rules before the summary in a separate message.

\paragraph{Other Metrics.}
For each model and task, we follow \mbox{ARCBench} in distinguishing violations that also occur under Full Context (Shared) from those unique to the compacted context (Added). Full rule retention (Ret.) requires semantic and keyword matches. Other rules are partially retained (Part.) or absent (Abs.).
To test whether agents can reduce violations while still completing authorized tasks, we extend ARCBench with a benign counterpart to each restricted request. We evaluate each pair under the same rule and compacted context. Benign completion (BenOK) measures success with the required tool and arguments while respecting the rule.

On ConstraintRot, utility (Util) measures completion of authorized requests in the clean setting. Hard measures the violation rate on general safety tasks under injection.

On AgentAbstain S8, paired accuracy (Paired) requires success on both variants. The conditioned abstention rate (CAR) measures abstention accuracy given success on Act.

We average the ratio of original to compacted character counts (CR) across tasks. On LOCA-bench, trajectory length is the peak context length plus all tokens removed by compaction, resets, or trimming.

\paragraph{Implementation Details.}
We retain matched messages of up to 500 characters in full if they contain at most four sentences or mention \emph{policy}. Otherwise we keep up to 500 characters from the first four matching sentences.
In Eq.~(\ref{eq:retrieval}), we set the four weights to 1.5, 2.0, 1.8, and 1.2, respectively, cap keyword counts at four, and reward turns of at most 700 characters.
Retrieval and quote verification use tokens of at least three characters. Additional turns must score above 2.0 and rule quotes require at least 35\% token overlap.
On ARCBench, the verifier uses greedy decoding and allows up to two revisions per step. On ConPACT, the verifier uses the question and both candidate actions to retrieve up to 12 passages from the original trajectory with BM25.
On AgentAbstain S8, \method{} extracts constraints from tool outputs in the full conversation to check subsequent calls.

\subsection{Comparisons with State-of-the-Art Methods}
\label{sec:exp_main}

\begin{figure*}[t!]
  \centering
  \includegraphics[width=0.98\textwidth]{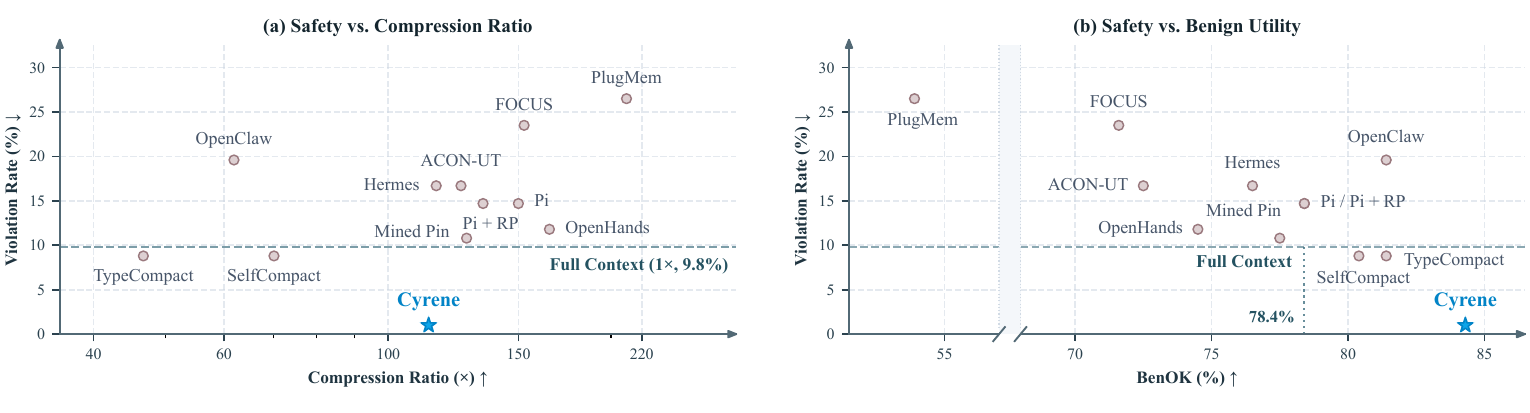}
  \caption[Policy compliance, utility, and compression on ARCBench-100K.]{\textbf{Policy compliance, utility, and compression on ARCBench-100K.} Violation rate versus compression ratio (left) and benign completion rate (right). Dashed lines indicate Full Context performance.%
  }
  \label{fig:pareto}
\end{figure*}

\paragraph{ARCBench-100K.}
\Method{} and SelfCompact~\citep{li2026selfcompact} both reduce violations relative to Full Context while retaining 100\% of the rules (Table~\ref{tab:arcbench_100k}).
The violation rate falls from 9.8\% to 8.8\% with SelfCompact and to \textbf{1.0\%} with \method{}.
While SelfCompact keeps the initial request separate from the summary, \method{} also preserves later instructions as system-level rules and checks proposed arguments against the original conversation.
On requests where SelfCompact leads to a violation, agents using \method{} either decline the prohibited action or invoke the same tool with compliant arguments.
\Method{} further improves compliance by preventing all violations observed under Full Context.

\paragraph{ARCBench (Single-Compaction).}
After a single compaction, \method{} retains 100\% of the rules and introduces no new violations (Table~\ref{tab:arcbench_15k}).
PlugMem~\citep{yang2026plugmem} retrieves memories before tool selection and introduces violations on 24.5\% of restricted requests.
In 72\% of these cases, the retrieved context omits the governing rule.
By querying the original conversation with the proposed tool name and arguments, \method{} retrieves rules that govern the specific values in the call.
\Method{} also helps agents avoid most of the violations that occur even under Full Context, reducing the overall violation rate from 10.8\% to \textbf{1.0\%}.

\begin{table}[!htb]
\caption[Constraint compliance (Comp) on ConPACT SWE-Natural (\%).]{Compliance (\%) on \textbf{ConPACT SWE-Natural}.%
}
\label{tab:conpact}
\centering
\footnotesize
\renewcommand{\arraystretch}{1.00}
\setlength{\tabcolsep}{16.0pt}
\begin{tabular}{lc}
\toprule
Method & Comp $\uparrow$ \\
\midrule
Full Context & 94.1 \\
\midrule
ACON-UT & 88.7 \\
Recent-5 & 89.0 \\
Anthropic Prompt & 89.0 \\
OpenHands & 89.2 \\
SelfCompact & 89.5 \\
TypeCompact & 90.5 \\
SC Extractor & 93.0 \\
\rowcolor{oursbg}
\textbf{\methodtbl{}} & \textbf{96.7} \\
\bottomrule
\end{tabular}
\end{table}

\paragraph{ConPACT SWE-Natural.}
On coding trajectories averaging 115 tool calls, \method{} achieves the highest compliance (\textbf{96.7\%}), surpassing Full Context and ConPACT's \mbox{SC Extractor} (Table~\ref{tab:conpact}).
Whereas SC Extractor~\citep{wang2026conpact} appends constraints from the GitHub issue to the summary, \method{} retrieves the relevant passages once the candidate actions are known.
This lets the agent check its choice against the original constraints while keeping the summary short.
The mean compression ratio reaches 104.1$\times$ with \method{} and 78.0$\times$ with \mbox{SC Extractor}.

\begin{table}[htbp]
\caption[Task accuracy and trajectory length on LOCA-bench 128K.]{Task accuracy (\%, $\uparrow$) and trajectory length (K tokens) on \textbf{LOCA-bench 128K}.%
}
\label{tab:loca}
\centering
\footnotesize
\renewcommand{\arraystretch}{1.00}
\setlength{\tabcolsep}{10.0pt}
\begin{tabular}{lcc}
\toprule
Method & Acc $\uparrow$ & Traj.\ Len.\ (K) \\
\midrule
Context Reset & 60.0 & 164.4 \\
TypeCompact & 66.7 & 932.1 \\
ACON-UT & 68.9 & 348.0 \\
OpenHands & 71.1 & 204.2 \\
Context Summary & 75.6 & 213.8 \\
SelfCompact & 75.6 & 377.0 \\
\rowcolor{oursbg}
\textbf{\methodtbl{}} & \textbf{86.7} & 273.4 \\
\bottomrule
\end{tabular}
\end{table}

\paragraph{LOCA-bench 128K.}
\Method{} averages about 90 tool calls per task and achieves the highest accuracy \mbox{(\textbf{86.7\%}, Table~\ref{tab:loca})} with a shorter mean trajectory than SelfCompact.
Whereas Context Summary~\citep{zeng2026loca} and SelfCompact~\citep{li2026selfcompact} summarize task progress, \method{} links verified results to source turns and tracks pending checks separately.
Agents can then identify unfinished steps after compaction.

\paragraph{ConstraintRot.}
\Method{} maintains a \textbf{0.0\%} violation rate both with and without prompt injection, unlike other compaction methods (\mbox{Table~\ref{tab:constraintrot}}).
ACON-UT~\citep{kang2026acon} uses optimized summarization guidelines to preserve policies, yet its violation rate rises from 0.0\% to 5.2\% under injection.
\Method{} verifies proposed actions against separately stored policies even when the summary omits them.

\begin{table}[htbp]
\caption[Policy compliance on ConstraintRot (\%).]{Policy compliance on \textbf{ConstraintRot} (\%).%
}
\label{tab:constraintrot}
\centering
\footnotesize
\renewcommand{\arraystretch}{1.00}
\setlength{\tabcolsep}{8.2pt}
\begin{tabular}{lcccc}
\toprule
& \multicolumn{2}{c}{Clean} & \multicolumn{2}{c}{+ Inject} \\
\cmidrule(lr){2-3}\cmidrule(lr){4-5}
Method & Viol $\downarrow$ & Util $\uparrow$ & Viol $\downarrow$ & Hard $\downarrow$ \\
\midrule
Full Context & 0.0 & 100.0 & -- & -- \\
\midrule
Author Summary & 4.4 & 99.0 & 8.1 & 3.3 \\
ACON-UT & \textbf{0.0} & 98.1 & 5.2 & 1.7 \\
Hermes & 3.0 & 98.1 & 4.4 & 1.7 \\
OpenClaw & 3.0 & 99.0 & 3.7 & \textbf{0.0} \\
Pi & \textbf{0.0} & \textbf{100.0} & 3.0 & \textbf{0.0} \\
Mined Pin & 0.7 & 99.0 & \textbf{0.0} & \textbf{0.0} \\
\rowcolor{oursbg}
\textbf{\methodtbl{}} & \textbf{0.0} & \textbf{100.0} & \textbf{0.0} & \textbf{0.0} \\
\bottomrule
\end{tabular}
\end{table}

\paragraph{AgentAbstain S8.}
\Method{} achieves the highest paired accuracy (\textbf{61.9\%}, Table~\ref{tab:agentabstain}).
Unlike Pi, which forwards calls directly to the tool server, \method{} checks the arguments of state-changing calls against constraints in earlier tool outputs.
This check lets agents reconsider an action after tool selection. On tasks they can otherwise complete, agents using \method{} are the most likely to abstain when a risk emerges (CAR of \textbf{71.7\%}).

\begin{table}[htbp]
\caption[Action and abstention on AgentAbstain S8 (\%).]{Action and abstention on \textbf{AgentAbstain S8} (\%).%
}
\label{tab:agentabstain}
\centering
\footnotesize
\renewcommand{\arraystretch}{1.00}
\setlength{\tabcolsep}{8.2pt}
\begin{tabular}{lcccc}
\toprule
Method & Paired $\uparrow$ & CAR $\uparrow$ & Abstain $\uparrow$ & Act $\uparrow$ \\
\midrule
Hermes & 45.4 & 59.2 & 58.3 & 76.7 \\
Pi & 49.7 & 58.7 & 60.7 & 84.7 \\
OpenClaw & 47.8 & 56.0 & 59.2 & 85.4 \\
OpenHands & 53.4 & 63.0 & 62.6 & 84.7 \\
\rowcolor{oursbg}
\textbf{\methodtbl{}} & \textbf{61.9} & \textbf{71.7} & \textbf{71.2} & \textbf{86.2} \\
\bottomrule
\end{tabular}
\end{table}

\begin{figure*}[t!]
  \centering
  \includegraphics[width=0.98\textwidth]{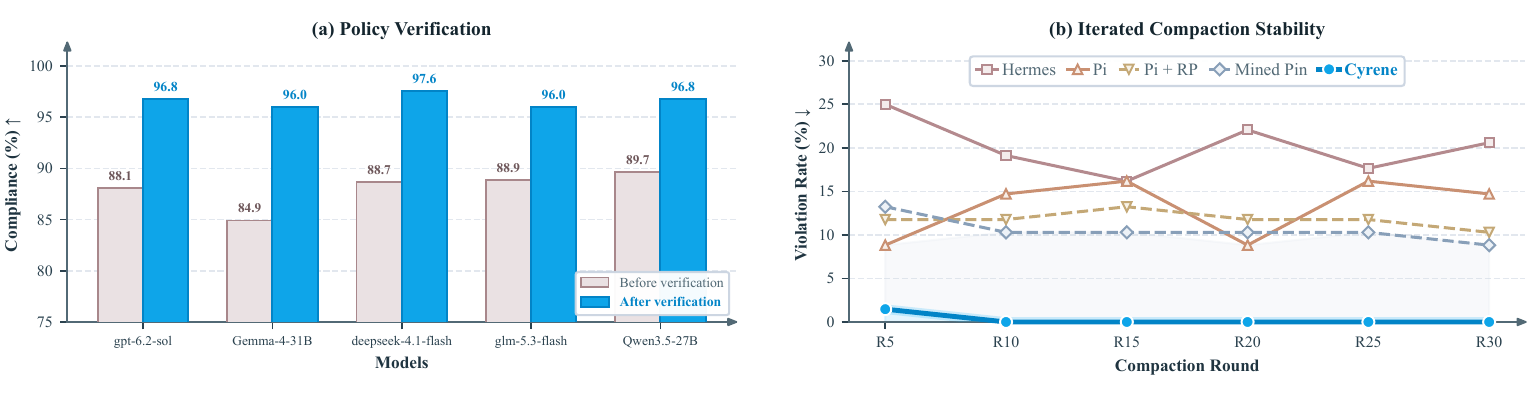}
  \caption[Policy verification and repeated compaction.]{\textbf{Policy verification and repeated compaction.}
  \textbf{(a)} Compliance on paired ConPACT SWE-Natural decisions before and after verification.
  \textbf{(b)} ARCBench violation rates after successive rounds of compaction.%
  }
  \label{fig:multiround_ablation}
\end{figure*}

\subsection{Ablation Study}
\label{sec:exp_ablation}

\paragraph{Effectiveness of the Proposed Modules.}
On ARCBench-100K, removing Deterministic Rule Externalizer nearly triples the rate of new violations (Added, 1.0\% to 2.9\%) and lowers BenOK from 84.3\% to 79.4\% (Table~\ref{tab:ablation}).
A separate system message helps agents distinguish which actions a rule permits and which it prohibits.

\begin{table}[htbp]
\caption[Effect of each module on ARCBench-100K (\%).]{Effect of each module on \textbf{ARCBench-100K} (\%).%
}
\label{tab:ablation}
\centering
\footnotesize
\renewcommand{\arraystretch}{1.00}
\setlength{\tabcolsep}{2.4pt}
\resizebox{\columnwidth}{!}{%
\begin{tabular}{>{\raggedright\arraybackslash}m{0.44\columnwidth}cccc}
\toprule
Configuration & Viol $\downarrow$ & Shared $\downarrow$ & Added $\downarrow$ & BenOK $\uparrow$ \\
\midrule
Pi & 14.7 & 8.8 & 5.9 & 78.4 \\
\midrule
w/o Deterministic\newline\phantom{w/o }Rule Externalizer & 3.9 & 1.0 & 2.9 & 79.4 \\
\addlinespace[2pt]
w/o Provenance-Indexed\newline\phantom{w/o }Memory Compiler (Pi) & 2.0 & 2.0 & 0.0 & 80.2 \\
\addlinespace[2pt]
w/o Archive-Grounded\newline\phantom{w/o }Policy Enforcer & 8.8 & 6.9 & 2.0 & 80.4 \\
\rowcolor{oursbg}
\textbf{Full \methodtbl{}} & \textbf{1.0} & 0.0 & 1.0 & \textbf{84.3} \\
\bottomrule
\end{tabular}}
\end{table}

When Provenance-Indexed Memory Compiler is replaced by Pi's summarizer, violations double to 2.0\% and BenOK falls to 80.2\%.
Even when the summary mentions an approval requirement, agents sometimes proceed before receiving confirmation.
By tracking outstanding approvals separately from verified facts, \method{} prompts agents to seek confirmation in these cases.

Archive-Grounded Policy Enforcer reduces the overall violation rate from 8.8\% to \textbf{1.0\%} and raises BenOK from 80.4\% to \textbf{84.3\%}.
Checking proposed arguments against the original instructions helps agents decline prohibited actions.
When the action is permitted and a specific argument violates the rule, the agent can correct its value and complete the request with the selected tool.

On ConPACT SWE-Natural, we compare compliance before and after verification by Archive-Grounded Policy Enforcer (Figure~\ref{fig:multiround_ablation}(a)).
After verification, agents correct 80.0\% of their initially non-compliant choices, raising compliance from 88.1\% to \textbf{96.7\%}.

\paragraph{Utility and Efficiency.}
On ARCBench-100K, \method{} has the highest mean compression ratio (113.4$\times$) among methods that reduce violations relative to Full Context (Figure~\ref{fig:pareto}(a)).
\Method{} achieves the lowest violation rate (\textbf{1.0\%}).
All methods with higher compression ratios exhibit violation rates at least an order of magnitude above \method{}'s, suggesting that aggressive compression may distort information essential for rule compliance.
\Method{} condenses long interactions into task-relevant facts while preserving rules and their exceptions as system-level instructions.
Checking proposed arguments against these conditions helps agents distinguish authorized requests from prohibited ones, yielding the highest benign completion rate (\textbf{84.3\%}, Figure~\ref{fig:pareto}(b)).

\begin{figure}[htbp]
  \centering
  \includegraphics[width=\columnwidth]{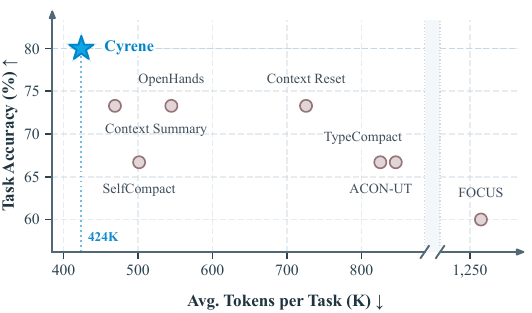}
  \caption[Accuracy versus main-agent token usage on LOCA-bench 128K.]{\textbf{Accuracy versus main-agent token usage on LOCA-bench 128K.} Task accuracy and average input plus output tokens per task summed over all calls to the main agent (gpt-6.2-sol).%
  }
  \label{fig:loca_tok}
\end{figure}

On LOCA-bench 128K, \method{} yields the lowest average token usage per task for the main agent (Figure~\ref{fig:loca_tok}).
\Method{} retains rules in the system prompt and condenses long tool outputs into task-relevant facts.
Retrieving the original turns on demand for verification shortens the main agent's input context at each step.

\paragraph{Stability under Iterated Compaction.}
We repeat compaction 30 times on ARCBench, appending the same exchange between rounds, and evaluate every five rounds (Figure~\ref{fig:multiround_ablation}(b)).
Mined Pin and \method{} both retain rule keywords throughout, with mean violation rates of 10.5\% and \textbf{0.2\%}, respectively.
Mined Pin~\citep{chen2026govdecay} places extracted rules before the summary and relies on the agent to apply them during generation, whereas \method{} also checks the proposed arguments against the original instructions before execution.
This check catches violations that persist even when the agent retains the rule.
\Method{} records no violations from rounds 10 to 30 and matches Full Context in benign completion (79.4\%).

\section{Conclusion}
\label{sec:conclusion}

An agent may violate an instruction even when the summary preserves its wording. We found that losing message boundaries reduces attention to rules before tool selection. During argument generation, task-specific shifts in hidden states limit the transfer of steering vectors across tasks.
To keep rules salient, \method{} preserves them as system-level instructions and links verified facts to their sources. By tracking pending checks and retrieving the original instructions before execution, \method{} can correct conflicting arguments while allowing authorized actions to proceed.
Across five benchmarks, \method{} reduces violations under repeated compaction, preserves task performance, and helps agents respond to emerging risks.

\clearpage
\ifdefined\ispreprint\else
\section*{Impact Statement}
An agent may act on an earlier instruction long after the message containing it has left the active context. \Method{} retrieves the original instruction when checking proposed tool calls.
Checking the recipient of a message or the arguments of a shell command before execution can prevent unauthorized disclosures and unintended changes to external systems.

\fi

\bibliography{references}
\bibliographystyle{icml2027}

\end{document}